%% file: agentsubbench_arxiv_alter.tex
\documentclass{article}
\usepackage{iclr2027_conference,times}
\usepackage{arxiv_overrides}
\input{math_commands.tex}

\usepackage{graphicx,booktabs,amssymb,float,longtable}
\usepackage{tabularx}
\usepackage{pgfplots}
\pgfplotsset{compat=1.17}
\usepackage{hyperref}
\usepackage{xurl}
\newcolumntype{Y}{>{\raggedright\arraybackslash}X}
\hypersetup{pdftitle={IMPACT: Measuring Conditional Workflow Responses to Single-Span Model Substitution in Stateful LLM Agents},pdfauthor={Anonymous authors}}
\title{IMPACT: Measuring Conditional Workflow Responses to Single-Span Model Substitution in Stateful LLM Agents}
\author{\textbf{Yuncan Zhang}\textsuperscript{1},
\textbf{Yilang Tan}\textsuperscript{1},
\textbf{Wenshuang Shen}\textsuperscript{1},
\textbf{Zongze Yan}\textsuperscript{1},
\textbf{Fujun He}\textsuperscript{2}%
\thanks{Corresponding author.},
\textbf{Wenqing Chen}\textsuperscript{1},
\\
\textbf{Huaxiang Cai}\textsuperscript{3},
\textbf{Nianji Zhan}\textsuperscript{4},
\textbf{Zibin Zheng}\textsuperscript{1}
\\[1ex]
\textsuperscript{1}School of Software Engineering, Sun Yat-sen University \\
\textsuperscript{2}School of Computing and Artificial Intelligence, Southwest Jiaotong University \\
\textsuperscript{3}Independent Researcher \\
\textsuperscript{4}Merchants Union Consumer Finance Company Limited
}

\newcommand{\Tspan}{T_{\mathrm{span}}}
\newcommand{\NS}{\operatorname{NetSaving}}
\newcommand{\DS}{\operatorname{DirectSaving}}
\newcommand{\CC}{\operatorname{CompensationCost}}
\newcommand{\LCB}{\operatorname{LCB}}
\newcommand{\UCB}{\operatorname{UCB}}
\begin{document}
\maketitle
\begin{abstract}
Selectively replacing individual language-model invocations with smaller models can reduce inference cost in LLM agents. Yet an agent call is not an independent request: its output can alter subsequent actions, state transitions, observations, and computation. Local model quality and invocation cost therefore provide only a partial view of a substitution, whose effects may propagate through the rest of the workflow. We present IMPACT, a workload-agnostic intervention methodology for measuring conditional workflow responses to single-span model substitution. Starting from a common restored pre-invocation state, IMPACT uses a four-condition protocol to separate replay fidelity, continuation variation, baseline-model resampling, and candidate substitution. It estimates substitution effects from repeated matched baseline continuations, treating the recorded trajectory as one realization of the baseline workflow. IMPACT characterizes each intervention through local behavior, downstream propagation, final task quality and collateral state outcomes, and resource use, and relates these responses to conditions available before the target invocation. We instantiate IMPACT across six cohorts spanning AppWorld, LoCoMo, and SWE-bench, four agent implementations, and 88,080 live continuations. Across these populations, baseline executions vary, local agreement and final quality often diverge, and resource savings do not consistently align with task outcomes. The resulting conditional response atlas summarizes how substitution effects vary with execution context and population and provides evidence for offloading decisions under explicit quality, risk, and resource objectives. The code is available at: \url{https://github.com/tanylang/AgentSubBench}
\end{abstract}
\section{Introduction}
\label{sec:introduction}
LLM agents invoke language models to choose tools, construct arguments, interpret observations, and revise plans. These calls occur inside a stateful execution, where one output can change later actions, state transitions, and observations. Assigning selected functions to smaller models is attractive for reducing inference cost~\citep{slmposition}, but local model quality and invocation cost do not determine the resulting workflow. We therefore ask: \emph{how does a stateful agent workflow respond when one model invocation is replaced by another?}

A local substitution can affect the workflow in qualitatively different ways. Different query arguments may still retrieve the required information; an invalid API choice will trigger diagnosis and retry; a locally valid action may instead propagate an error through later state transitions. Even when the task eventually succeeds, the execution path and resource use may differ substantially. Evaluating a substitution therefore requires following its consequences through the live continuation.

The continuation itself is also stochastic. Even without substitution, regenerating the target with the original model can change the suffix, and fixing the recorded target output still leaves variation in later execution. A recorded trajectory therefore captures only one realization of the baseline workflow~\citep{randomevals}. This makes model substitution a controlled-intervention problem: the effect of changing one invocation must be separated from the variability that occurs under the baseline model itself.

\begin{figure}[t]
\centering
\includegraphics[width=\linewidth]{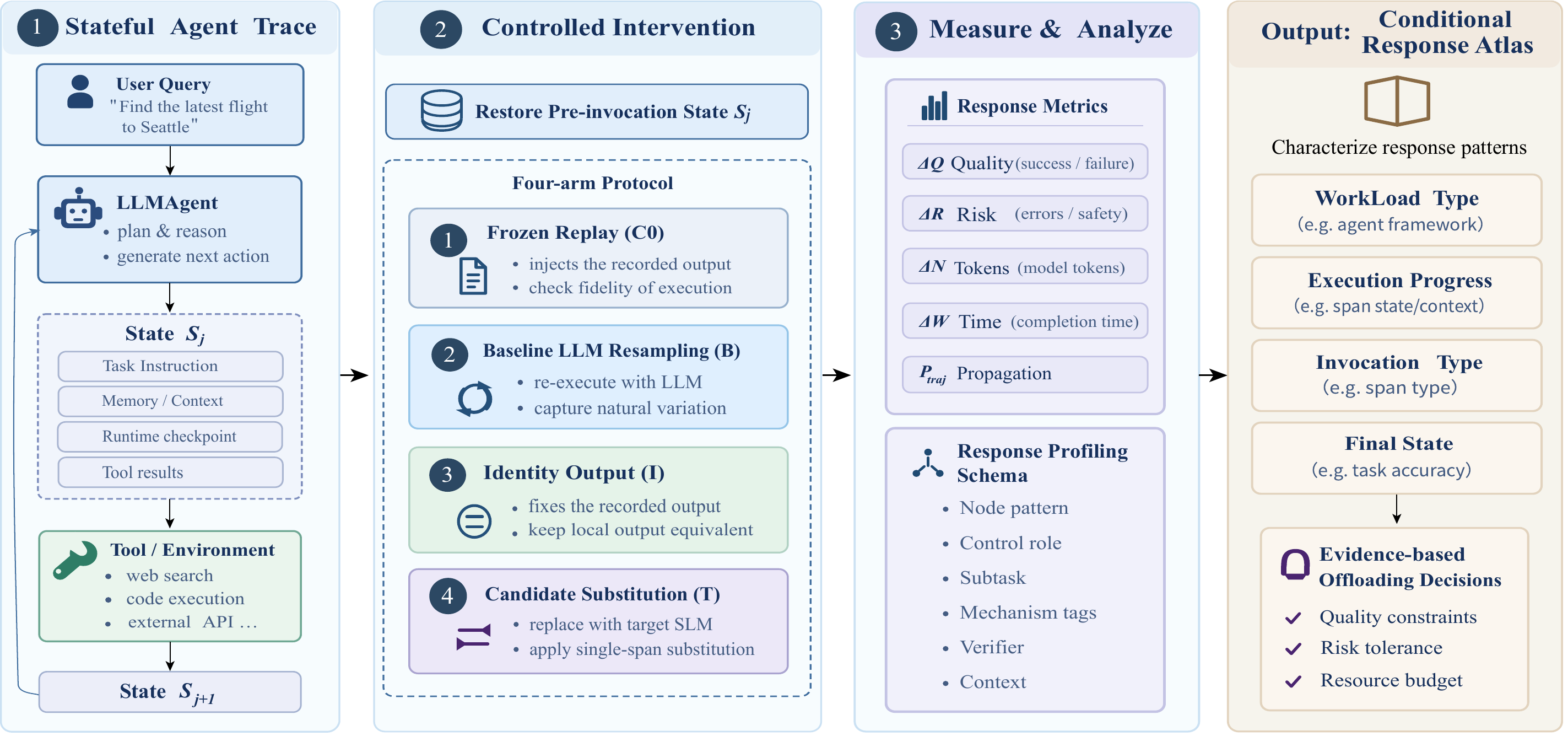}
\caption{IMPACT has three measurement phases; the conditional response atlas is their output. $C0$ audits replay fidelity before the three live arms. Population context, pre-decision conditions, and retrospective diagnostics remain distinct from response outcomes.}
\label{fig:pipeline}
\end{figure}

IMPACT (\emph{Intervention Measurement and Profiling of Agent-Call Trajectories}) addresses these measurement problems with an end-to-end intervention pipeline. Phase~1 records validated physical LM invocations and restorable execution state. Phase~2 executes matched $C0/I/B/\Tspan$ conditions from a common pre-invocation state. Phase~3 measures local, downstream, final, and resource responses and relates them to execution conditions and retrospective mechanisms. Figure~\ref{fig:pipeline} summarizes the pipeline.

\paragraph{Research questions.}
We organize the study around three questions:
\begin{enumerate}
\item \textbf{RQ1: Controlled measurement.} How can the workflow effect of a single model substitution be identified under stochastic agent continuation?
\item \textbf{RQ2: Workflow response.} How does a single-span substitution change local validity, downstream execution, final quality, collateral risk, token use, and completion time?
\item \textbf{RQ3: Conditional structure.} Which pre-decision execution conditions are associated with distinct workflow-response regimes, and how stable are these associations across repeated measurements and populations?
\end{enumerate}

\paragraph{Contributions.}
IMPACT provides a workload-agnostic intervention methodology that connects trace collection and replayable execution state to the four-condition $C0/I/B/\Tspan$ protocol. This decomposition separates replay validity, fixed-output continuation variation, baseline-model regeneration, and candidate substitution as distinct sources of workflow variation. It introduces a baseline-variability-aware comparison in which substitution effects are estimated from repeated matched $B$ continuations, with $C0$ auditing replay fidelity and $I$ exposing continuation variation. It also characterizes substitution as a conditional workflow response that keeps local validity, downstream propagation, final quality, collateral risk, token use, and completion time as distinct response dimensions. The resulting population-conditioned response atlas organizes this evidence for offloading decisions under declared objectives.

\paragraph{Key findings.}
Across six cohorts and 88,080 live continuations spanning transactional tool use, long-horizon memory, and software engineering, repeated baseline executions can diverge from the recorded trajectory. Local agreement, final task quality, and resource response also separate: changed local actions can still lead to successful completion, while downstream continuation can amplify or erase target-level savings. These responses vary with execution context and population, and coarse span labels do not consistently identify the same regimes across agents and workloads.


\section{Conditional Workflow Response as Evidence for Offloading Decisions}
\label{sec:formulation}
Model substitution changes one physical LM invocation $s_j$ at restored pre-invocation state $S_j$. Let $H$ denote the fixed agent implementation, including its parser and continuation policy. Baseline arm $B$ regenerates the target with deployment $D_L$; treatment $\Tspan$ uses candidate deployment $D_m$ only at $s_j$. Both then follow the same baseline continuation policy. Repeated matched executions estimate the treatment-versus-control contrast \citep{rubin1974}.

\subsection{Conditional Workflow Response}
Repeated execution from a matched state induces a response distribution
\begin{equation}
\mathcal P_a(\,\cdot\mid S_j,H,D_L,D_m),\qquad a\in\{B,\Tspan\},
\label{eq:response-distribution}
\end{equation}
because neither target generation nor the live suffix is deterministic. For a declared profile $x$, IMPACT summarizes the response as
\begin{equation}
\mathcal R(x,D_m)=(\Delta Q,\Delta R,\mathcal P_{\rm traj},\Delta N,\Delta W),
\label{eq:workflow-response}
\end{equation}
where $\Delta N$ and $\Delta W$ are treatment-minus-baseline model-token use and post-intervention completion time, and $\mathcal P_{\rm traj}$ retains propagation diagnostics. With strict success $S_a=\mathbb{I}[F_a=1\land K_a=0]$, where $F_a$ is task success and $K_a$ a prohibited state change,
\begin{equation}
\Delta Q=\E[S_{\Tspan}\mid x,D_m]-\E[S_B\mid x],\quad
\Delta R=P(K_{\Tspan}=1\mid x,D_m)-P(K_B=1\mid x).
\label{eq:response}
\end{equation}
Profiles are population- and deployment-conditioned: repeated trials at one checkpoint estimate local variation. Conditional effect estimation motivates separating subgroup discovery from estimation \citep{athey2016}; IMPACT therefore reports interpretable response strata.

\subsection{Quality, Risk, Resource, and Evidence}
For a declared cost $C$, define $\NS(x,D_m)=\E[C_B\mid x]-\E[C_{\Tspan}\mid x,D_m]$. A population supports offloading only when quality meets a chosen non-inferiority margin $\epsilon$, treatment collateral risk stays within budget $\delta$, and net saving is positive. We report $\Delta R$ as the substitution-induced risk change, while the decision criterion uses the absolute treatment-risk budget $\delta$. Finite-sample support requires
\begin{equation}
\LCB(\Delta Q)\ge-\epsilon,\qquad
\UCB(P(K_{\Tspan}=1\mid x,D_m))\le\delta,\qquad
\LCB(\NS)>0.
\label{eq:criterion}
\end{equation}
These bounds concern a conditioned population and require replay validity, pre-specified inference, and profile support. Tokens and time remain separate resource objectives. An output is \emph{workflow-compatible} when its continuation stays within declared tolerances. Only pre-decision information supports selection; retrospective descriptors explain realized responses. Appendix~\ref{app:e} gives inference details.

\subsection{Downstream Compensation}
For additive resources,
\begin{equation}
C_a=C_a^{\rm target}+C_a^{\rm cont}+C_a^{\rm overhead},
\label{eq:cost-partition-main}
\end{equation}
so
\begin{equation}
\NS=\underbrace{\E[C_B^{\rm target}-C_{\Tspan}^{\rm target}]}_{\DS}
-\underbrace{\E[C_{\Tspan}^{\rm cont}-C_B^{\rm cont}]}_{\CC}
-\Delta O.
\label{eq:compensation-identity}
\end{equation}
Here $\Delta O=\E[C_{\Tspan}^{\rm overhead}-C_B^{\rm overhead}]$ is treatment-minus-baseline intervention-specific overhead. The reported cohorts use native recovery; resource accounting is detailed in Appendix~\ref{app:e}. Continuation response is signed: substitution can lengthen or shorten the suffix, but extra work alone does not directly indicate that this constitutes a repair and fast failure is not useful saving.

\section{Trace Collection and Span Construction}
\label{sec:benchmark}
Phase~1 records what the agent actually executes before assigning analytical workflow labels. Workload adapters expose restorable state, action/tool interfaces, evaluator hooks, and side-effect semantics; agent adapters identify physical LM invocations and continuation points.

\paragraph{Physical span and raw trace.}
A \emph{span} is one physical LM invocation. Its raw record contains the exact request and output, tool/action events, checkpoint identifiers, timestamps, evaluator provenance, and restoration/continuation handles. Control roles, mechanism tags, and response profiles are derived later in Phase~3. Appendices~\ref{app:a}--\ref{app:b} specify adapter and record interfaces.

\paragraph{Eligibility and validation.}
Successful native traces supply candidate points. Eligibility requires reconstructing the request and pre-state and evaluating the live continuation; native success alone does not establish replay fidelity. Parse failures after valid restoration remain outcomes. Risky but measurable spans remain eligible. Appendix~\ref{app:c} specifies replay predicates.

\section{Intervention and Measurement Protocol}
\label{sec:protocol}
Phase~2 restores independent copies of the same pre-span state while fixing the request, schemas, parser, continuation policy, and budgets. In the four-condition $C0/I/B/\Tspan$ protocol, $C0$ is a pre-measurement replay-fidelity validation experiment; $I$, $B$, and $\Tspan$ are the live continuation arms. $C0$ injects the recorded target output and checks the declared request/state/action/evaluator predicates. All six cohorts passed C0.

\begin{figure}[t]
\centering
\includegraphics[width=.85\linewidth]{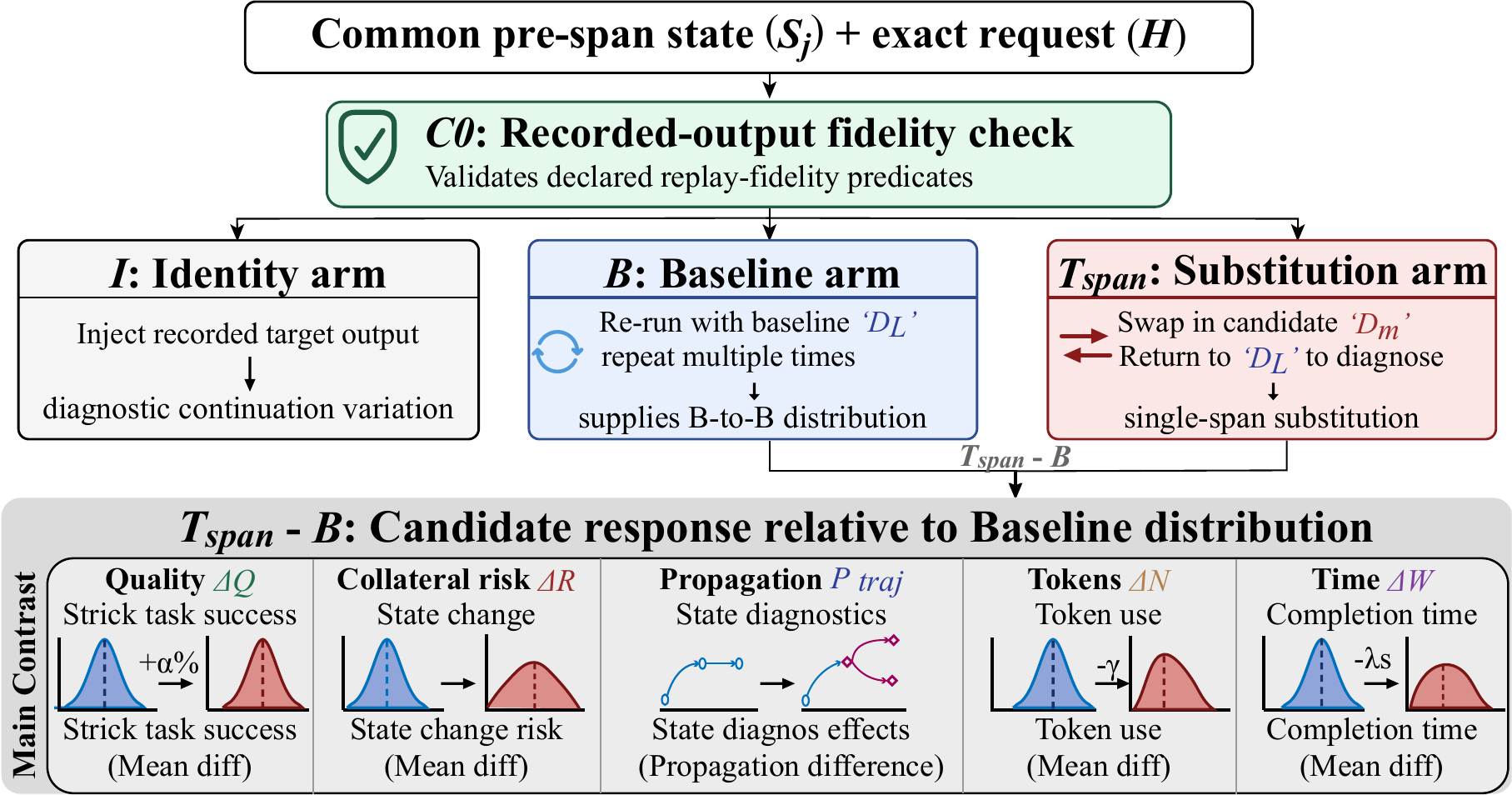}
\caption{Four-condition measurement protocol. $C0$ passes its declared replay-fidelity validation before the live arms. $I$ diagnoses continuation variation with the target fixed; repeated $B$ runs supply the baseline workflow distribution; $\Tspan-B$ measures the single-span substitution response under the same continuation policy.}
\label{fig:overview}
\end{figure}

\subsection{Controls and Live Continuation}
Recorded-output continuation $I$ fixes the recorded target output and measures live continuation variability. Baseline-model resampling $B$ regenerates the target and supplies the matched execution distribution. Single-span substitution $\Tspan$ changes only the target model; all later calls return to the baseline deployment and respond to the resulting state. The primary contrast is $\Tspan-B$, with native recovery retained in both arms. Figure~\ref{fig:overview} summarizes the protocol; Appendix~\ref{app:d} gives the step-by-step specification.
\input{updates/v13_identification_table}

\subsection{Response, Cost and Inference}
Run IDs link target outputs, downstream actions, final outcomes, and resources. The cost window extends from target-call start to completion or termination. Native retries belong to continuation; intervention-specific verification, fallback, or rollback belongs to overhead. Failures retain consumed resources, and tokens and elapsed time are measured separately.

Arm order is randomized within checkpoint blocks and comparable runs are interleaved. Inference preserves task/trace dependence; repetitions are not independent tasks. We report uncertainty alongside point estimates \citep{rliable}. Appendix~\ref{app:e} gives accounting, resampling, and confirmation requirements.

\section{Response Profiling and Experimental Setup}
\label{sec:setup}
Phase~3 relates measured responses to execution conditions using a workload-agnostic schema.

\subsection{Response Profiling Schema}
For an analyzed span, IMPACT uses
\begin{equation}
\phi_s=(\text{node pattern},\text{control role},\text{subtask},
\text{mechanism tags},\text{verifier},\text{context}),
\label{eq:descriptor}
\end{equation}
with task condition $z_t$, agent condition $a_H$, and deployment $D_m$ kept separate. We distinguish pre-decision conditions, retrospective mechanism descriptors, and outcomes. Only pre-decision information supports prospective selection; retrospective descriptors explain realized response. Appendix~\ref{app:h} defines feature timing and the atlas inventory.

\subsection{Workloads, Agents, and Cohorts}
We evaluate transactional tool use with AppWorld \citep{appworld}, long-horizon memory with LoCoMo/LangGraph/LangMem \citep{locomo}, and software engineering with SWE-bench/mini-SWE-agent \citep{swebench,sweagent,minisweagent}. AppWorld uses SimplifiedFunctionCallingAgent and Tau2-LLMAgent, giving four agent implementations overall. Appendix~\ref{app:a} details adapters and evaluators.

The baseline endpoint is Qwen3.8-27B and the candidate is Qwen/Qwen3.5-9B. All live arms use native recovery only. Six cohorts yield 88,080 live continuations; SWE-bench contributes 134 intervention points over four Django instances with ten repeats per arm. Appendix~\ref{app:f} gives the full cohort inventory and execution/analysis configuration; Appendix~\ref{app:c} records the six successful C0 audits.

We report strict task success, adapter-specific collateral evidence, signed token response, and target-start-to-termination completion time. Local equivalence and control-flow metrics characterize propagation. AppWorld/LoCoMo new-cohort intervals use task-cluster resampling; SWE uses a 2,000-replicate span bootstrap over the measured spans. Appendix~\ref{app:e} defines uncertainty scope.

\section{Empirical Findings and Evaluation}
\label{sec:results}
E1--E3 answer RQ1--RQ2; E4 characterizes the conditional structure and stability addressed by RQ3.
\input{updates/v11_overview_table}

\subsection{Why the Native Trace Is Not the Counterfactual Baseline}
\emph{E1 / RQ1.}
\input{updates/e1}

\subsection{Local Agreement Does Not Determine Final Success}
\emph{E2 / RQ2.}
\input{updates/e2}
\input{updates/v11_local_final_figure}

\subsection{A Local Substitution Induces a Signed Workflow Response}
\emph{E3 / RQ2.}
\input{updates/e3}
\input{updates/v10_response_figure}

\subsection{Conditional Response Atlas}
\emph{E4 / RQ3.}
\input{updates/e4}
\input{updates/v13_main_atlas_table}
\input{updates/v13_same_task_case}

\subsection{Stability and Cross-Population Heterogeneity}
\input{updates/v5_stability}
\begin{figure}[ht]
\centering
\includegraphics[width=.55\linewidth]{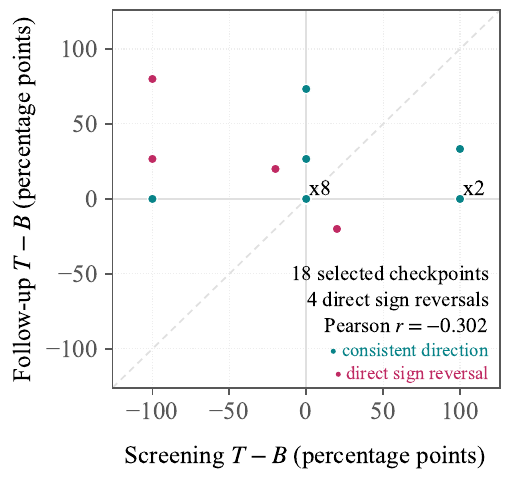}
\caption{Strict-success contrast ($\Tspan-B$) at the same 18 checkpoints in five-repeat screening and fifteen-repeat selected follow-up. Four sign reversals and a wide spread show limited repeated-checkpoint stability; selection on screening extremes limits population interpretation.}
\label{fig:selection-stability}
\end{figure}


\section{Related Work}
\label{sec:related}
\textbf{Agent benchmarks and stateful evaluation.} Benchmarks expose executable state, tool interaction, and intermediate trajectories across web, tool-use, memory, and software-engineering tasks \citep{agentbench,webarena,browsergym,agentboard,appworld,toolsandbox,taubench,gaia2,swebench,locomo}. Shared-control and safety benchmarks extend this coverage to user--agent interaction, risky tools, prompt injection, and harmful requests \citep{tau2bench,toolemu,agentdojo,agentharm}. They supply tasks and evaluators. IMPACT takes one physical LM invocation as the intervention unit and repeatedly restores its pre-state to measure substitution response against baseline execution variability \citep{randomevals}. Our Tau2-agent cohort uses AppWorld.

\textbf{Efficient agentic inference and small models.} Smaller-model deployment motivates selective substitution \citep{slmposition}. Routing systems assign requests, reasoning steps, or workflow components to cheaper models \citep{frugalgpt,routellm,steer,aims,graphplanner,murakkab}; context-reduction methods reduce accumulated input \citep{acon,agentdiet}. IMPACT supplies workflow-level evidence for such allocation decisions by isolating one substituted invocation and following its live continuation. Its measurement unit separates target efficiency from the quality and resource response of subsequent execution.

\textbf{Trajectory and intervention evaluation.} ReAct and Reflexion connect actions with later observations and feedback \citep{react,reflexion}. Trajectory analyses expose intermediate structure, failures, and downstream effects \citep{agenttrace,graphtrace,traceeval,seagenttraj,mast,agentdebug}. Fault-injection studies such as MAS-FIRE perturb agent or inter-agent behavior to characterize propagation and recovery \citep{masfire,traxr}, whereas IMPACT intervenes on the deployed model at one native LM invocation and estimates its response relative to repeated matched baseline execution. It combines matched baseline resampling, single-span treatment, and joint local/downstream/final/resource measurement \citep{rubin1974,athey2016}; the atlas organizes observed conditional associations without attributing them to causal effects of the descriptors.

\textbf{Closest intervention studies.} The Replay Gap uses live branching rollouts and matched same-model controls to show that static replay can mischaracterize model switching in SWE-bench agents \citep{replaygap}. IMPACT addresses a broader measurement question: given one physical LM invocation, how should the workflow response to its substitution be estimated and characterized? Its four-condition design separately audits replay fidelity, measures fixed-output continuation variation, resamples the baseline target, and evaluates the candidate substitution. The resulting estimand is paired with local, propagation, final-quality, collateral-risk, token, and time responses, and is organized by population and pre-decision conditions.


\section{Discussion and Conclusion}
\label{sec:discussion}
IMPACT separates local agreement, final quality, collateral effects, and resource response when measuring single-span model substitution in stateful agents. Repeated matched baselines show that a native trace is only one realization of the baseline workflow. Across the measured cohorts, local mismatch can coexist with final success, and downstream continuation can amplify or erase target-level savings. AppWorld, LoCoMo, and SWE-bench exhibit different response regimes, motivating population-conditioned workflow measurement.

The evidence covers sampled AppWorld traces, ten LoCoMo conversations with 1,986 QA instances, and four SWE-bench Django instances. The selected AppWorld follow-up is outcome-selected; SWE uncertainty characterizes measured spans. The reported responses instantiate one baseline/candidate deployment pair, consistent with the estimand in Eq.~(\ref{eq:response-distribution})--(\ref{eq:workflow-response}), which conditions response on the agent and deployments $H,D_L,D_m$; IMPACT does not assume a model-independent offloadability profile, and additional model pairs constitute new deployment populations measured with the same protocol. The atlas organizes evidence for offloading decisions while separating pre-decision conditions from retrospective explanation. IMPACT measures one-span substitution; persistent post-fork model switching and deployment-specific hardware or monetary effects remain outside the present estimand.


\label{main:last}
\clearpage
\subsection*{AI use statement}
AI assisted with organizing research materials, checking bibliographic metadata, editing prose, assembling LaTeX, and checking compilation and layout. Measured numbers are derived from the project experimental records and analysis outputs. All AI-assisted work was reviewed by the authors, who remain responsible for the scientific claims, citations, equations, results, code, and final manuscript.
\subsection*{Reproducibility statement}
Appendices~\ref{app:a}--\ref{app:e} specify workload/agent integration, raw span records, replay controls, intervention arms, response metrics, and statistical procedures. The released analysis snapshot contains the final six cohorts reported in Section~\ref{sec:setup}, including the final 134-point SWE-bench cohort. Reproduction requires the corresponding checkpoints, model/agent revisions, evaluator versions, C0 validation records, exact resampling settings, and run-linked resource records. Appendix~\ref{app:f} reports the final experimental inventory and validity provenance; Appendices~\ref{app:g}--\ref{app:j} provide the supporting results and conditional analyses.
\bibliography{agentsubbench_iclr2027}
\bibliographystyle{iclr2027_conference}
\clearpage
\appendix

\section{Workload and Agent Integration}
\label{app:a}
IMPACT uses a workload adapter and an agent adapter so that trace collection is independent of any one benchmark. The workload adapter provides the task/state object, checkpoint/restore operations, action interface, side-effect semantics, and evaluator. The agent adapter identifies physical LM invocations, tool/action events, and continuation points. Adapter revisions and evaluator revisions are part of the experiment manifest.

\input{updates/v12_adapter_contract}

\paragraph{AppWorld.}
AppWorld supplies simulated application/database state, API actions, and state-based task evaluation \citep{appworld}. The measured populations include the 48-checkpoint Simplified screen, its selected 18-checkpoint follow-up, a disjoint re-collected 84-checkpoint Simplified screen, and the 44-checkpoint Tau2 cohort. These are sampled intervention populations.

\paragraph{LoCoMo.}
LoCoMo supplies long-range conversational-memory questions \citep{locomo}. The measured adapter uses a LangGraph ReAct loop with LangMem-backed memory access. The LoCoMo cohort contains 2,623 QA-stage physical invocations over all ten conversations: 1,567 tool-argument-generation calls and 1,056 final-synthesis calls. The measured spans are read-only with respect to external application state, which makes the workload informative for testing whether a coarse read-only label predicts quality safety.

\paragraph{SWE-bench and mini-SWE-agent.}
SWE-bench supplies repository-changing software-engineering tasks \citep{swebench}. We use the official mini-SWE-agent implementation maintained by the SWE-agent project \citep{sweagent,minisweagent}. Its official repository asks users to cite the SWE-agent NeurIPS 2024 paper for academic attribution \citep{sweagent}. The SWE-bench cohort covers four Django instances (10097, 10880, 10914, and 13933). A physical span is the $k$-th LM invocation; shell/git/Python/test commands form the action interface, and official SWE-bench pass is the strict task outcome. The cohort contains 134 intervention points, with 10 repetitions per arm.

\section{Trace Collection and Raw Span Records}
\label{app:b}
Phase~1 records execution before applying the analytical schema. The harness logs LM calls, tool/action events, observations, state/checkpoint identifiers, timing, and evaluator provenance. A physical span is one LM invocation.

\input{updates/v12_raw_schema}

\paragraph{Raw span record.}
Each raw span stores the exact model request and output contract, generated output, tool calls/results, pre-state restoration handle, target start time, end/termination time, agent/workload identity, deployment identity, and run linkage. The continuation point identifies where live execution resumes. Raw records keep source/runtime identity even when later analysis groups several spans under one role or subtask.

\paragraph{No Phase-1 semantic labeling assumption.}
Node pattern, control role, subtask, mechanism tags, verifier class, first-use status, propagation class, and offloadability are not required to collect the trace. They are derived or attached in Phase~3. This prevents the collection layer from baking in one workload's control vocabulary.

\section{Replayability and Checkpointing}
\label{app:c}
An intervention point is replay-eligible when its exact target request, parser/schema, pre-state, and live continuation can be reconstructed and evaluated. Successful native execution supplies a candidate point but does not certify replay fidelity.

\paragraph{Checkpoint contents.}
The checkpoint includes workload state, agent-visible conversation/context, tool/environment state needed for continuation, request/schema information, model/deployment identity, and evaluator provenance. Hashes or normalized fingerprints are retained where the adapter supports them. Ephemeral fields are normalized only when the fidelity predicate declares them non-semantic.

\paragraph{$C0$: replay-fidelity validation.}
$C0$ restores the checkpoint, injects the recorded target output, executes the declared action/continuation, and checks the adapter-specific request/state/action/evaluator predicates. A C0 pass certifies those declared predicates. All six measured cohorts passed their declared pre-run C0 validation. Table~\ref{tab:v12-replay-audit} is the cohort-level record of validation provenance and outcomes, distinguishing source populations subjected to validation from intervention populations subjected to measurement.
\input{updates/v12_replay_audit}

\section{Controlled Intervention Protocol}
\label{app:d}
Figure~\ref{fig:overview} (main text) summarizes the four-condition protocol; this appendix specifies each arm in detail.
All live arms restore independent copies of the same eligible pre-span state and fix the request, parser/schema, environment configuration, baseline continuation policy, and budgets.
\input{updates/v12_protocol_steps}

\paragraph{$I$: recorded-output continuation.}
$I$ injects the original target output and then executes a live baseline continuation. It diagnoses suffix variability conditional on a fixed native target output.

\paragraph{$B$: baseline-model resampling.}
$B$ regenerates the target using the baseline model and continues live with the baseline policy. Repeated $B$ runs supply the decision-relevant reference distribution for ordinary model and workflow variability.

\paragraph{$\Tspan$: single-span substitution.}
$\Tspan$ changes only the target deployment; every later LM call returns to the baseline deployment and responds to the resulting live state. The primary substitution contrast is $\Tspan-B$. Parse errors, failed tool calls, and failed final evaluations after valid restoration remain treatment outcomes.

\paragraph{Blocking and replication.}
Arm repetitions are blocked by checkpoint and comparable arm runs are interleaved where supported. The AppWorld/LoCoMo cohorts use the repetition counts reported in Table~\ref{tab:app-inventory}; the SWE-bench cohort uses ten repetitions for each arm. Replication improves precision at sampled checkpoints but does not create new independent tasks.

\section{Response Metrics and Statistical Methods}
\label{app:e}
IMPACT keeps response coordinates separate until a declared deployment objective combines them.

\paragraph{Quality, risk, and local response.}
Strict success requires final task success together with satisfaction of any declared prohibited-state predicate. Local equivalence is adapter-specific: structured tool/API equivalence for AppWorld/LoCoMo and equality of the target command multiset for the SWE-bench adapter. Local parse/verifier outcomes, patch equivalence, and final task success are reported separately. Collateral-state evidence is therefore evaluated separately from final-answer evaluation.

\paragraph{Propagation and control-flow response.}
Downstream traces support path overlap, branch novelty, decision/observation rhythm, retries, and first-divergence diagnostics. SWE-bench maps shell actions to command classes and computes metrics such as ToolSeqJaccard, NewBranchRate, ObserveChaining, SameToolPersistence, ParamMatchRate, and downstream LM rounds. These are retrospective response descriptors.

\paragraph{Token and time accounting.}
For additive cost, DirectSaving compares target use and CompensationCost compares live continuation use. Net token saving is $N_B-N_{\Tspan}$. Completion time is measured from target start to completion/termination:
\[
W_a=t_{\rm completion/termination,a}-t_{\rm target\ start,a}.
\]
The elapsed-time field is \texttt{replay\_meta.elapsed\_ms}. The cohorts add no intervention-specific model verification, fallback, or rollback policy. Native recovery is charged to continuation. Recorded tokens and target-to-termination elapsed time retain any overhead included in those measurement boundaries.
For SWE-bench the task wall-clock export uses this target-start timing boundary; target latency and downstream wall time are also retained for decomposition. Positive time saving means $W_B-W_{\Tspan}>0$.

\paragraph{Uncertainty and dependence.}
Repeated runs at one checkpoint are not independent tasks, so test choice must follow the experimental unit and dependence structure \citep{dror2018}. Bootstrap intervals follow the general resampling principle \citep{efron1979}; clustered populations require resampling and inference rules that respect the cluster structure and cluster count \citep{clusterbootstrap,clusterinference}. The AppWorld/LoCoMo new-cohort intervals reported in the main paper use task-cluster resampling as documented by their analysis export. SWE control-flow and subgroup intervals use a 2,000-replicate span bootstrap; because the cohort contains only four Django instances, these intervals characterize the measured span set and are not presented as task-level generalization. Prospective offloadability additionally requires pre-specified non-inferiority, risk, and utility bounds \citep{noninferiority,equivalence}. Zero observed collateral events likewise do not establish zero deployment risk; exact independent-binomial bounds are only a reference point when replay observations are dependent \citep{clopperpearson}.

\paragraph{Confirmation and selection.}
Screening can discover profiles, but confirmation fixes hypotheses, features, margins, and analysis before measurement; task-disjoint transfer additionally withholds test tasks from feature and threshold selection. These are requirements for decision evidence. Eq.~(\ref{eq:criterion}) requires explicit non-inferiority, absolute risk, and resource bounds; a nonsignificant contrast alone is insufficient.

\section{Measurement Validity and Experimental Inventory}
\label{app:f}
\input{updates/v13_runtime_configuration}
\begin{table}[H]
\centering
\caption{Final intervention inventory used in all reported analyses. The selected follow-up reuses outcome-selected Simplified checkpoints.}
\label{tab:app-inventory}
\begin{tabular}{@{}lrrr@{}}
\toprule
Cohort & Points (tasks/questions) & Repeats/arm & Analyzed live runs\\
\midrule
AppWorld Simplified screen & 48 (17) & 5 & 720\\
AppWorld selected follow-up & 18 (12) & 15 & 810\\
AppWorld Tau2 & 44 (4) & 10 & 1,320\\
AppWorld Simplified expanded & 84 (12) & 10 & 2,520\\
LoCoMo LangGraph & 2,623 (1,056) & 10 & 78,690\\
SWE-bench mini-SWE-agent & 134 (4) & 10 & 4,020\\
\midrule
Total analyzed continuations & -- & -- & 88,080\\
\bottomrule
\end{tabular}
\end{table}

Repeated $B$ runs contain both success and failure at 1/48, 6/18, 11/44, 23/84, 384/2,623, and 3/134 sampled points, respectively. This is the empirical reason to retain repeated $B$. The selected 18-point follow-up is a stability study. All reported SWE-bench summaries use the same final 134-point intervention manifest.

\section{Full Intervention Results}
\label{app:g}
\input{updates/v13_resampling_detail}

Tables~\ref{tab:v2-quality} and~\ref{tab:v2-utility} report cohort-level strict success and resource response for all six analyzed populations. Table~\ref{tab:v9-new-cohorts} retains the task-cluster intervals for the re-collected AppWorld and LoCoMo cohorts, while Table~\ref{tab:v11-swe-summary} records the SWE aggregate with its separately defined span-bootstrap uncertainty.
\input{updates/v9_detailed_tables}
\input{updates/v9_new_cohorts}
\input{updates/v11_swe_summary_table}
\input{updates/v12_swe_arm_details}
\input{updates/v11_swe_controlflow_table}
\input{updates/v13_local_final_detail}
\input{updates/v13_resource_detail}

Full run-linked and control-flow rows remain in the analysis artifact; the appendix reports cohort-level summaries and selected conditional analyses.

\section{Conditional Response Analysis}
\label{app:h}
\begin{figure}[t]
\centering
\includegraphics[width=\linewidth]{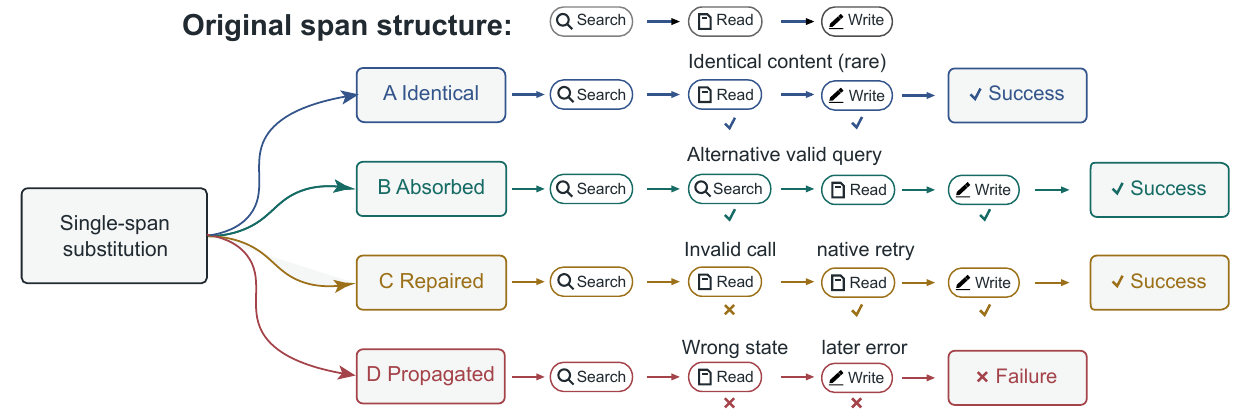}
\caption{A local substitution can be absorbed, repaired, or propagated through the workflow. The paths are conceptual examples; final quality, collateral effects, and resource use are measured separately.}
\label{fig:motivation}
\end{figure}

Phase~3 derives an analytical schema only after raw trace collection. For an analyzed span,
\[
\phi_s=(\text{node pattern},\text{control role},\text{subtask},
\text{mechanism tags},\text{verifier},\text{context}),
\]
with task, agent/architecture, and deployment conditions stored separately.

\paragraph{Feature timing.}
Pre-decision conditions may include declared node/control information known before generation, output contract, prefix-observable first use, invocation index or relative progress when the denominator is known, current context/memory state, and prefix tool history. Retrospective descriptors include realized single/multi-call shape, actual read/write effects, repair/retry, first divergence, and propagation. Outcomes include final quality, collateral state, tokens, and time. Retrospective descriptors and realized target output cannot be used as same-invocation routing features.
\input{updates/v13_final_atlas_inventory}
\input{updates/v12_feature_audit}
\input{updates/v4_cross_agent}
\input{updates/v13_appworld_detail}

\paragraph{Cross-workload phase evidence.}
\input{updates/v9_cross_workload}

\paragraph{SWE-bench progress and position.}
Table~\ref{tab:v11-swe-position} reports a normalized position stratification of the SWE-bench traces. Because total final-trace length is not inherently known at an online decision point, relative $k$/final steps is descriptive unless the horizon is supplied independently. Early positions preserve quality at the aggregate resolution but incur a large token penalty; middle/late point estimates are token-positive. The pre-decision prefix-progress measure, \texttt{prompt\_msgs}, shows a similar token pattern. Wall-clock response moves in the same broad direction but has wide subgroup intervals.
\input{updates/v11_swe_position_table}
\input{updates/v11_swe_position_figure}

Prefix message count gives a similar pattern: the low-progress group averages $-78.0$k net token saving, while middle/high progress point estimates are positive. Recent command-class repetition correlates strongly with progress and is therefore retained as an observation. The AppWorld-style long-tutorial first-tool-call condition does not occur in this SWE adapter. These negative/collinear findings are part of the atlas because descriptor usefulness is workload-dependent.

\section{Stability and Cross-Population Evidence}
\label{app:i}
The selected 18-checkpoint AppWorld follow-up measures repeated-checkpoint stability. The five-repeat screening and fifteen-repeat follow-up contrasts have Pearson correlation $-0.302$, Spearman correlation $-0.356$, mean absolute change 47.4 percentage points, and four direct sign reversals. Selection on screening extremes makes regression to the mean a competing explanation.

\paragraph{Screening versus follow-up.}
Figure~\ref{fig:selection-stability} plots the strict-success contrast at the same 18 checkpoints; the wide spread and four sign reversals support the population-conditioned interpretation above.

The disjoint AppWorld-84 cohort, LoCoMo, and SWE-bench provide cross-population evidence, while the selected follow-up shows limited repeated-checkpoint stability. These measurements show limited repeated-checkpoint stability and cross-population heterogeneity, supporting population-conditioned interpretation. They do not constitute a held-out predictor test: selection on noisy screening estimates and adaptive reuse limit the transfer interpretation \citep{cawley2010,reusableholdout}.

\section{Qualitative Cases}
\label{app:j}
Two measured AppWorld follow-up checkpoints illustrate why local and final outcomes cannot be collapsed. At \texttt{fac291d\_1}, invocation 5 (final synthesis), all 15 treatment outputs fail the recorded parser, local verifier, and stored equivalence checks, yet all 15 pass the final task evaluator. This can occur when task state already satisfies the evaluator or when the malformed target output is irrelevant to the final predicate.

At \texttt{4ec8de5\_2}, invocation 0, stored equivalence passes in all 15 treatment runs while strict success is 12/15. Thus local equivalence is not sufficient for final success either. These cases supplement the unconditional cohort comparisons.
\input{updates/v12_qualitative_cases}

\end{document}

%% file: math_commands.tex
\usepackage{amsmath,amsfonts,bm}

\def\eqref#1{equation~\ref{#1}}

\def\1{\bm{1}}

\DeclareMathAlphabet{\mathsfit}{\encodingdefault}{\sfdefault}{m}{sl}
\SetMathAlphabet{\mathsfit}{bold}{\encodingdefault}{\sfdefault}{bx}{n}

\newcommand{\E}{\mathbb{E}}



%% file: updates/v13_identification_table.tex
\begin{table}[t]
\centering\small
\setlength{\tabcolsep}{4pt}
\caption{Identification logic: each condition or contrast isolates one source of workflow variation that would otherwise be conflated. Figure~\ref{fig:overview} shows the corresponding execution flow.}
\label{tab:identification}
\begin{tabularx}{\linewidth}{@{}p{.20\linewidth}X@{}}
\toprule
Condition / contrast & Source of variation isolated\\
\midrule
$C0$ & Replay-fidelity validity; pre-measurement gate\\
$I$ & Live suffix variation with the target output fixed\\
$B$ & Ordinary baseline workflow distribution\\
$B-I$ & Added variation from baseline target regeneration\\
$\Tspan$ & Candidate-substituted workflow\\
$\Tspan-B$ & Single-span substitution response\\
\bottomrule
\end{tabularx}
\end{table}

\noindent This decomposition lets the primary $\Tspan-B$ contrast measure substitution against the baseline workflow distribution, while $B-I$ diagnoses the added effect of baseline-model resampling; neither contrast is identifiable from a single execution arm.

%% file: updates/v11_overview_table.tex
\begin{table}[H]
\centering
\caption{Cohort-level treatment response. Strict success and local equivalence are treatment-arm rates. $\Delta Q$ is $\Tspan-B$ in percentage points; positive net-token and time values favor treatment. Follow-18* is an outcome-selected stability follow-up. SWE-bench uses the final 134-point intervention cohort.}
\label{tab:v11-overview}
\begin{tabular}{@{}lrrrrr@{}}
\toprule
Cohort & T/B strict (\%) & T local eq. (\%) & $\Delta Q$ & Net tok. (k) & Time save (s)\\
\midrule
Sim-48 & 57.9 / 55.8 & 35.4 & $+2.1$ & $-47.44$ & $+35.79$\\
Follow-18* & 73.0 / 59.6 & 27.8 & $+13.3$ & $+62.53$ & $+67.37$\\
Tau2-44 & 64.8 / 64.1 & 13.6 & $+0.7$ & $-3.03$ & $+9.65$\\
Sim-84 & 53.2 / 58.2 & 28.7 & $-5.0$ & $+28.54$ & $+27.05$\\
LoCoMo-2623 & 83.3 / 93.1 & 44.0 & $-9.8$ & $+2.86$ & $+0.84$\\
SWE-bench & 99.5 / 99.6 & 9.0 & $-0.1$ & $-12.61$ & $-2.98$\\
\bottomrule
\end{tabular}
\end{table}

%% file: updates/e1.tex
A native trace supplies only one baseline realization. Regenerating the target and fixing its recorded output produce different reference distributions: in the selected AppWorld follow-up, $B-I=-17.0$ percentage points while $\Tspan-B=+13.3$ points. Repeated $B$ runs contain both successes and failures at 1/48, 6/18, 11/44, 23/84, 384/2,623, and 3/134 checkpoints in the six cohorts, directly exposing ordinary execution variability. $B-I$ is a resampling contrast. We therefore interpret substitution against repeated matched $B$ runs. Appendix~\ref{app:g} reports all contrasts and checkpoint counts.

%% file: updates/e2.tex
Local agreement and final task quality can diverge. Figure~\ref{fig:v11-local-final} shows this separation across the six cohorts: SWE-bench treatment reproduces the original target command in only 9.0\% of runs while 99.5\% pass the final evaluator. AppWorld cases also show locally equivalent outputs followed by final failure (Appendix~\ref{app:j}). Local agreement therefore does not determine workflow quality.

The continuation changes as well: SWE-bench command overlap, branching, observation rhythm, and downstream model calls shift after substitution. Appendix~\ref{app:g}, Table~\ref{tab:v11-swe-control}, reports these diagnostics and exact outcome counts. Collateral evidence remains adapter-specific: SWE uses repository/trajectory diagnostics alongside official task success.

%% file: updates/v11_local_final_figure.tex
\begin{figure}[H]
\centering
\begin{tikzpicture}
\begin{axis}[
  width=.78\linewidth,height=5.0cm,
  xmin=0,xmax=50,ymin=50,ymax=102,
  xlabel={Treatment local equivalence (\%)},
  ylabel={Treatment strict success (\%)},
  grid=major, grid style={dotted},
  clip=false
]
\addplot+[only marks,mark=*] coordinates {(35.4,57.9)};
\node[anchor=south west] at (axis cs:35.4,57.9) {Sim-48};
\addplot+[only marks,mark=*] coordinates {(27.8,73.0)};
\node[anchor=south west] at (axis cs:27.8,73.0) {Follow-18*};
\addplot+[only marks,mark=*] coordinates {(13.6,64.8)};
\node[anchor=south west] at (axis cs:13.6,64.8) {Tau2-44};
\addplot+[only marks,mark=*] coordinates {(28.7,53.2)};
\node[anchor=north west] at (axis cs:28.7,58.2) {Sim-84};
\addplot+[only marks,mark=*] coordinates {(44.0,83.3)};
\node[anchor=south east] at (axis cs:44.0,83.3) {LoCoMo-2623};
\addplot+[only marks,mark=*] coordinates {(9.0,99.5)};
\node[anchor=north west] at (axis cs:9.0,99.5) {SWE};
\end{axis}
\end{tikzpicture}
\caption{Local agreement is not a proxy for final workflow quality. The most extreme case is SWE-bench: only 9.0\% of treatment runs reproduce the original target command, while 99.5\% pass the final SWE-bench evaluator. Points are descriptive cohort aggregates; Follow-18* is outcome-selected.}
\label{fig:v11-local-final}
\end{figure}

%% file: updates/e3.tex
Direct target savings do not determine workflow savings. All six cohorts save target tokens, but continuation response changes the net sign. LoCoMo uses 2.86k fewer mean tokens and finishes 0.84 s sooner while losing 9.8 percentage points of strict success. SWE-bench preserves near-saturated success, yet downstream continuation reverses its target-token saving and erases the target-latency gain. Figure~\ref{fig:v10-response} summarizes the six quality/resource responses; Appendix~\ref{app:g} gives target, continuation, and completion-time decompositions with uncertainty.

%% file: updates/v10_response_figure.tex
\begin{figure}[H]
\centering
\begin{minipage}[t]{0.48\linewidth}
  \includegraphics[width=.96\linewidth]{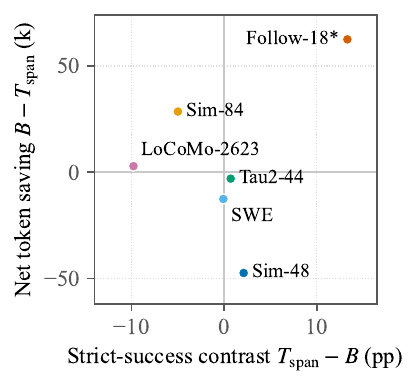}
  \centerline{(a) Token response}
\end{minipage}
\hfill
\begin{minipage}[t]{0.48\linewidth}
  \includegraphics[width=.96\linewidth]{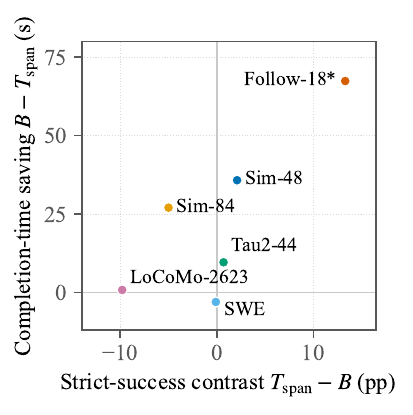}
  \centerline{(b) Time response}
\end{minipage}
\caption{Quality and resource responses across the six measured cohorts. Positive horizontal values favor treatment quality; positive vertical values indicate resource saving. The quadrants show that resource reduction and quality preservation are distinct response coordinates. Follow-18* is the outcome-selected stability follow-up; SWE-bench uses the final 134-point intervention cohort.}
\label{fig:v10-response}
\end{figure}

%% file: updates/e4.tex
Coarse labels do not determine response across populations. Role-conditioned AppWorld behavior differs by agent; all measured LoCoMo spans are read-only despite a negative aggregate quality contrast; and SWE-bench shows near-saturated final success despite extensive local command changes. These descriptors do not consistently identify workflow-response regimes. 

Decision-time progress is one concrete example. In SWE-bench, the low/middle/high prefix-message groups have mean net token savings of $-78.0$k, $+36.6$k, and $+3.1$k, while treatment strict success remains 0.98, 1.00, and 1.00. The corresponding normalized final-position analysis shows the same broad token pattern, but its denominator is retrospective. We therefore treat prefix progress as decision-time evidence and normalized position as an explanatory diagnostic.

The atlas records favorable, unfavorable, redundant, non-discriminative, and unsupported evidence together, distinguishing pre-decision conditions from retrospective mechanisms. Table~\ref{tab:main-atlas} gives representative entries; Appendix~\ref{app:h}, Table~\ref{tab:final-atlas}, provides the complete inventory of descriptor families, timing, populations, and response evidence.

%% file: updates/v13_main_atlas_table.tex

\begin{table}[t]
\centering\small
\setlength{\tabcolsep}{3pt}
\renewcommand{\arraystretch}{1.5}
\caption{Representative entries from the conditional response atlas. Status describes the indicated response coordinate; Appendix~\ref{app:h} reports the complete inventory and uncertainty scope.}
\label{tab:main-atlas}
\begin{tabularx}{\linewidth}{@{}>
{\raggedright\arraybackslash}p{.17\linewidth}>{\raggedright\arraybackslash}p{.07\linewidth}>{\raggedright\arraybackslash}p{.12\linewidth}Y>{\raggedright\arraybackslash}p{.19\linewidth}@{}}
\toprule
Condition & Timing & Population & Measured response & Interpretation\\
\midrule
Role / mechanism & Pre / Retro & AppWorld & Response directions differ across agents. & Heterogeneous\\ \addlinespace[2pt]
Declared read-only & Pre & LoCoMo & $\Delta Q=-9.8$ pp while mean tokens and time decrease. & Mixed: quality-unfavorable, resource-favorable\\ \addlinespace[2pt]
Prefix progress & Pre & SWE-bench & Low/mid/high net saving $-78.0$k/$+36.6$k/$+3.1$k; treatment success $\approx .98/1/1$. & Informative in this population\\ \addlinespace[2pt]
Native target size & Retro & AppWorld & $\rho=.668$ versus $.068$ across the two agents. & Heterogeneous\\ \addlinespace[2pt]
Prefix tool-call count & Pre & SWE-bench & $\rho=.999$ with prefix-message count. & Redundant\\ \addlinespace[2pt]
Prior nonzero return code & Pre & SWE-bench & No quality discrimination across groups. & Non-discriminative\\
\bottomrule
\end{tabularx}
\end{table}

%% file: updates/v13_same_task_case.tex
\begin{table}[t]
\centering\small
\setlength{\tabcolsep}{4pt}
\caption{Two interventions on the same SWE-bench task (\texttt{django-10097}) with identical local mismatch and final success but opposite workflow-level resource responses.}
\label{tab:same-task}
\begin{tabularx}{\linewidth}{@{}Xcccc@{}}
\toprule
Intervention point & Local eq. & $B/\Tspan$ success & Net token saving & Time saving\\
\midrule
Early, $k=7/32$ & 0/10 & 10/10 / 10/10 & $-334.16$k & $-223.73$ s\\
Late, $k=24/32$ & 0/10 & 10/10 / 10/10 & $+281.73$k & $+245.21$ s\\
\bottomrule
\end{tabularx}
\end{table}

\noindent These are descriptive extremes, but they illustrate how similar local and final outcomes can coexist with opposite workflow-level resource responses.

%% file: updates/v5_stability.tex
The outcome-selected 18-checkpoint follow-up shows weak screening/follow-up stability, including four sign reversals; regression to the mean is a competing explanation. The disjoint AppWorld-84 cohort, LoCoMo, and SWE-bench further show that response structure changes across measured populations. Atlas entries are therefore population-conditioned evidence. Appendix~\ref{app:i} reports the full stability analysis.

%% file: updates/v12_adapter_contract.tex

\begin{table}[htbp]
\centering
\small
\setlength{\tabcolsep}{4pt}
\renewcommand{\arraystretch}{1.15}
\caption{Workload-adapter contract used by the three measured workload families. The contract fixes what must be exposed to Phase~1; analytical span labels are added only in Phase~3.}
\label{tab:v12-adapter}
\begin{tabularx}{\linewidth}{@{}>{\raggedright\arraybackslash}p{0.20\linewidth}YYY@{}}
\toprule
Field & AppWorld & LoCoMo & SWE-bench\\
\midrule
Persistent state & app/database state & conversation + memory state & repository/worktree\\
Action interface & API/tool calls & memory search + QA actions & shell/git/test commands\\
Checkpoint boundary & agent context + app state & graph context + memory state & agent context + repository state\\
Strict evaluator & AppWorld final/state evaluator & LoCoMo QA evaluator & official SWE-bench pass\\
Local equivalence & structured action/tool contract & tool-call or answer contract & target command multiset\\
Collateral/state evidence & declared app-state predicates & read-only measured QA scope & repository/trajectory diagnostics\\
Time boundary & target start $\rightarrow$ termination & target start $\rightarrow$ termination & target start $\rightarrow$ termination\\
\bottomrule
\end{tabularx}
\end{table}

%% file: updates/v12_raw_schema.tex
\begin{table}[htbp]
\centering
\small
\setlength{\tabcolsep}{4pt}
\renewcommand{\arraystretch}{1.1}
\caption{Phase-1 raw span record. These fields support restoration and audit.}
\label{tab:v12-raw-schema}
\begin{tabularx}{\linewidth}{@{}lY@{}}
\toprule
Field family & Recorded purpose\\
\midrule
Identity & workload/agent/task/trace/span/run identifiers and physical invocation index\\
Target request & exact model request, prompt/context hash, parser or output contract, deployment identity\\
Target output & generated/injected output and executed target tool/action events\\
Environment & checkpoint/state handle, restoration status/hash, workload-side action results\\
Continuation & live suffix linkage, downstream LM/tool events, termination reason\\
Evaluation & evaluator revision/source, final outcome, workload-specific state/risk evidence\\
Resources & target/downstream token counts, target generation latency, target-start-to-termination wall time\\
Provenance & native trace path or source record, arm, repetition/block identity, experiment revision\\
\bottomrule
\end{tabularx}
\end{table}

\begin{table}[htbp]
\centering
\small
\setlength{\tabcolsep}{4pt}
\renewcommand{\arraystretch}{1.15}
\caption{Examples of the same raw-span abstraction across workloads. Values are drawn from synchronized experiment records; the final row illustrates the Phase-3 mapping.}
\label{tab:v12-span-examples}
\begin{tabularx}{\linewidth}{@{}>{\raggedright\arraybackslash}p{0.16\linewidth}YYY@{}}
\toprule
 & AppWorld & LoCoMo & SWE-bench\\
\midrule
Example task & \texttt{23cf851\_3} & \texttt{conv-26:q088} & \texttt{django\_\_}\allowbreak\texttt{django-10097}\\
Physical target & invocation 0 & invocation 1 & $k$-th LM invocation\\
Restorable state & app + agent context & graph + memory context & repository + agent context\\
Action record & API/tool execution & memory/QA action & shell/git/test command\\
Evaluator & AppWorld final evaluator & answer-match evaluator & official SWE-bench evaluator\\
Phase-3 example & initial/tool selection & execution/memory operation & progress/command-flow descriptors\\
\bottomrule
\end{tabularx}
\end{table}

%% file: updates/v12_replay_audit.tex
\begin{table}[htbp]
\centering
\caption{Final C0 audit provenance and outcomes. All measured cohorts passed the adapter-specific frozen request/state/action/evaluator predicates. Source-audit counts and measured intervention points describe different populations; numerical audit totals are shown where recorded.}
\label{tab:v12-replay-audit}
\begin{tabularx}{\linewidth}{@{}p{.22\linewidth}p{.20\linewidth}lY@{}}
\toprule
Population & C0 audit result & Measured points & Audit provenance\\
\midrule
Simplified source & 53/53 passed & 48 & screen sampled from the audited source\\
Selected follow-up & All passed & 18 & inherited audited checkpoints from the screen\\
Tau2 source & 52/52 passed & 44 & frozen sampling manifest from the audited source\\
Simplified expanded & All passed & 84 & separate audit of the disjoint re-collected batch\\
LoCoMo source & 577/577 passed & 2,623 & sampled QA-stage invocations over 1,056 questions\\
SWE-bench & All passed & 134 & final cohort over four Django instances\\
\bottomrule
\end{tabularx}
\end{table}

%% file: updates/v12_protocol_steps.tex
\begin{table}[htbp]
\centering
\renewcommand{\arraystretch}{1.2}
\caption{Operational single-span measurement procedure. Invalid behavior after a valid restoration is retained as an outcome.}
\label{tab:v12-protocol}
\begin{tabularx}{\linewidth}{@{}rX@{}}
\toprule
Step & Procedure\\
\midrule
1 & Select a replay-eligible physical LM invocation and freeze its exact pre-span checkpoint, target request/contract, baseline deployment, evaluator, and budgets.\\
2 & Run $C0$: restore the checkpoint, inject the recorded target output, execute the declared continuation, and evaluate adapter-specific fidelity predicates.\\
3 & For each repetition of $I$, restore a fresh checkpoint copy, inject the recorded target output, and execute a live baseline-model continuation.\\
4 & For each repetition of $B$, restore a fresh copy, regenerate the target with the baseline model, and execute the same baseline-model continuation policy.\\
5 & For each repetition of $\Tspan$, restore a fresh copy, generate only the target with the candidate model, then return every downstream LM invocation to the baseline deployment.\\
6 & Retain parse errors, invalid tool calls, retries, exceptions, failed final evaluations, and all consumed tokens/time after valid restoration; do not post-select successful continuations.\\
7 & Link target, downstream, final-state/evaluator, token, and timing records by run/checkpoint identity; compute $\Tspan-B$ as the primary substitution contrast and use $I$ only as a continuation-variation diagnostic.\\
8 & Aggregate with the declared checkpoint/task dependence structure; repetitions within the checkpoint are not independent tasks.\\
\bottomrule
\end{tabularx}
\end{table}

%% file: updates/v13_runtime_configuration.tex
\paragraph{Serving, recovery, and variability controls.}
The baseline endpoint is Qwen3.8-27B and the candidate endpoint is Qwen/Qwen3.5-9B. All six cohorts use native recovery only. At each checkpoint, the live arms share the restored state, request, parser, baseline continuation policy, and budgets. $I$ measures continuation variability with the recorded target output fixed; $B$ additionally regenerates that output. Their contrast is interpreted within this matched execution configuration. Appendices~\ref{app:a}--\ref{app:c} define the adapter-specific checkpoint and evaluator contracts.

\begin{table}[htbp]
\centering\small
\renewcommand{\arraystretch}{1.3}
\caption{Execution and analysis configuration. Analysis-resampling seeds are distinct from model-generation seeds.}
\label{tab:runtime-provenance}
\begin{tabularx}{\linewidth}{@{}p{.27\linewidth}Y@{}}
\toprule
Field / scope & Configuration\\
\midrule
Endpoints; all cohorts & Baseline Qwen3.8-27B; candidate Qwen/Qwen3.5-9B\\
Recovery; all cohorts & Native recovery only; no added model verification/fallback/rollback policy\\
Checkpoint controls & Independent copies of the same pre-invocation state; fixed target request, parser, continuation policy, and budgets\\
Evaluator semantics & AppWorld task/state predicates; LoCoMo QA evaluation; SWE-bench official pass plus repository/trajectory diagnostics (Appendix~\ref{app:a})\\
C0 provenance & All six cohorts passed their declared replay-fidelity audit (Appendix~\ref{app:c})\\
Replication & Cohort-specific repeats per arm in Table~\ref{tab:app-inventory}\\
Expanded AppWorld / LoCoMo resampling & Task-cluster bootstrap, 10,000 replicates, analysis seed 20260924\\
SWE resampling & Span bootstrap, 2,000 replicates; intervals characterize the measured spans across four Django instances\\
\bottomrule
\end{tabularx}
\end{table}

%% file: updates/v13_resampling_detail.tex
\paragraph{Measured resampling contrast.}
Strict-success contrasts $(B-I,\Tspan-B,\Tspan-I)$ are $(-8.8,+2.1,-6.7)$, $(-17.0,+13.3,-3.7)$, $(-8.4,+0.7,-7.7)$, $(-0.4,-5.0,-5.4)$, $(-2.9,-9.8,-12.7)$, and $(+0.4,-0.1,+0.3)$ percentage points for the Simplified screen, selected follow-up, Tau2 screen, expanded Simplified screen, LoCoMo cohort, and SWE-bench cohort, respectively. Thus $I$ and $B$ can differ materially, but the magnitude is population-dependent; the primary substitution estimand remains matched $\Tspan-B$.

Repeated $B$ runs include both successes and failures at 1/48, 6/18, 11/44, 23/84, 384/2,623, and 3/134 checkpoints across the six cohorts. These within-checkpoint changes directly demonstrate baseline variability. $B-I$ is a resampling contrast, and $I$ is a fixed-output continuation diagnostic. Therefore, a substitution must be interpreted against the matched $B$ distribution.

%% file: updates/v9_detailed_tables.tex
\begin{table}[H]
\centering
\caption{Strict success: successes/runs (percent); $\Delta$ is $\Tspan-B$ in percentage points.}
\label{tab:v2-quality}
\begin{tabular}{@{}lrrrr@{}}
\toprule
Cohort & $I$ & $B$ & $\Tspan$ & $\Delta$\\
\midrule
Simplified, $48\times5$ & 155/240 (64.6) & 134/240 (55.8) & 139/240 (57.9) & $+2.1$\\
Follow-up, $18\times15$ & 207/270 (76.7) & 161/270 (59.6) & 197/270 (73.0) & $+13.3$\\
Tau2, $44\times10$ & 319/440 (72.5) & 282/440 (64.1) & 285/440 (64.8) & $+0.7$\\
Simplified, $84\times10$ & 492/840 (58.6) & 489/840 (58.2) & 447/840 (53.2) & $-5.0$\\
LoCoMo, $2623\times10$ & 25172/26230 (96.0)& 24417/26230 (93.1)& 21838/26230 (83.3)& $-9.8$\\
SWE-bench, $134\times10$ & 1329/1340 (99.2) & 1334/1340 (99.6) & 1333/1340 (99.5) & $-0.1$\\
\bottomrule
\end{tabular}
\end{table}

\begin{table}[H]
\centering
\caption{Mean resource response per intervention. Token columns are thousands; time reduction is $(W_B-W_T)/W_B$.}
\label{tab:v2-utility}\label{tab:v5-time}
\begin{tabular}{@{}lrrrr@{}}
\toprule
Cohort & Direct & Compensation & Net tokens & Time red.\\
\midrule
Simplified screen & $+1.06$ & $+48.50$ & $-47.44$ & 25.0\%\\
Selected follow-up & $+1.14$ & $-61.39$ & $+62.53$ & 25.3\%\\
Tau2 screen & $+0.13$ & $+3.16$ & $-3.03$ & 4.3\%\\
Simplified expanded & $+0.86$ & $-27.69$ & $+28.54$ & 10.6\%\\
LoCoMo cohort & $+0.32$& $-2.54$& $+2.86$& 7.2\%\\
SWE-bench & $+0.61$ & $+13.22$ & $-12.61$ & $-1.2\%$\\
\bottomrule
\end{tabular}
\end{table}

%% file: updates/v9_new_cohorts.tex

\begin{table}[H]
\centering
\small
\setlength{\tabcolsep}{4pt}
\renewcommand{\arraystretch}{1.3}
\caption{New-cohort checkpoint-level responses. Brackets are 95\% task-cluster bootstrap intervals. Net tokens are $B-\Tspan$; $\Delta W=W_{\Tspan}-W_B$.}
\label{tab:v9-new-cohorts}
\begin{tabularx}{\linewidth}{@{}lp{0.22\linewidth}p{0.28\linewidth}p{0.26\linewidth}@{}}
\toprule
Cohort & $\Delta Q$ (pp) & Net tokens (k) & $\Delta W$ (s)\\
\midrule
Simplified expanded & $-5.0$ [$-13.9,+4.6$] & $+28.54$ [$-36.68,+101.17$] & $-27.05$ [$-86.98,+32.15$]\\
LoCoMo cohort & $-9.8$ [$-11.2,-8.4$] & $+2.86$ [$+1.99,+3.76$] & $-0.84$ [$-1.51,-0.10$]\\
\bottomrule
\end{tabularx}
\end{table}
The intervals resample tasks with replacement and retain all sampled checkpoints within each resampled task (10,000 replicates; analysis seed 20260924). They quantify dependence-aware uncertainty for these descriptive cohort contrasts; they are not the non-inferiority/risk bounds required by Eq.~(\ref{eq:criterion}).

%% file: updates/v11_swe_summary_table.tex
\begin{table}[H]
\centering
\caption{SWE-bench aggregate response over the final 134 intervention points. $\Delta Q$ is $\Tspan-B$ strict-success difference. Net tokens and time saving are $B-\Tspan$. Intervals are the existing 2,000-replicate span bootstrap, so they characterize the measured span set.}
\label{tab:v11-swe-summary}
\begin{tabularx}{\linewidth}{@{}lrrX@{}}
\toprule
Metric & Point estimate & 95\% CI & Direction\\
\midrule
$\Delta Q$ (pp) & $-0.07$ & [$-0.52,+0.37$] & quality neutral at this resolution\\
Net token saving (k) & $-12.61$ & [$-39.84,+15.05$] & no aggregate token gain\\
Target latency saving (s) & $+3.05$ & [$-0.86,+7.01$] & target call faster\\
Completion-time saving (s) & $-2.98$ & [$-24.99,+16.86$] & no aggregate time gain\\
\bottomrule
\end{tabularx}
\end{table}

%% file: updates/v12_swe_arm_details.tex
\begin{table}[htbp]
\centering
\caption{SWE-bench arm-level outcomes for the final 134 intervention points (1,340 runs/arm). Patch equivalence compares the resulting patch with the recorded native patch when available.}
\label{tab:v12-swe-arms}
\begin{tabular}{@{}lrrr@{}}
\toprule
Metric & $I$ & $B$ & $\Tspan$\\
\midrule
Strict success (\%) & 99.18 & 99.55 & 99.48\\
Target local equivalence (\%) & 100.00 & 60.82 & 8.96\\
Patch equivalence (\%) & 86.34 & 86.27 & 82.76\\
Target tokens & 0 & 18.18k & 17.57k\\
Downstream tokens & 441.70k & 435.97k & 449.19k\\
Total recorded model tokens & 674.67k & 687.12k & 699.74k\\
Target latency (s) & 0 & 12.22 & 9.17\\
Downstream wall time (s) & 241.38 & 234.88 & 240.95\\
Post-target completion time (s) & 242.18 & 247.91 & 250.89\\
\bottomrule
\end{tabular}
\end{table}

\begin{table}[htbp]
\centering
\caption{Per-instance SWE-bench responses on the final 134-point intervention cohort. Net tokens and time saving use $B-\Tspan$; strict success and local equivalence are run-level rates.}
\label{tab:v12-swe-instance}
\begin{tabular}{@{}lrrrrr@{}}
\toprule
Instance & Spans & $I/B/T$ strict (\%) & T eq. (\%) & Net tok. (k) & Time save (s)\\
\midrule
Django-10097 & 31 & 96.8 / 98.1 / 97.7 & 9.7 & $-4.28$ & $-41.71$\\
Django-10880 & 37 & 100 / 100 / 100 & 10.8 & $-36.43$ & $-4.85$\\
Django-10914 & 40 & 100 / 100 / 100 & 12.5 & $-7.49$ & $+13.63$\\
Django-13933 & 26 & 99.6 / 100 / 100 & 0.0 & $+3.47$ & $+20.29$\\
\bottomrule
\end{tabular}
\end{table}

%% file: updates/v11_swe_controlflow_table.tex
\begin{table}[H]
\centering
\caption{Representative SWE-bench downstream changes for $\Tspan-B$ over the final 134-point SWE-bench cohort. Intervals are the existing 2,000-replicate span bootstrap and are descriptive within the four measured Django instances.}
\label{tab:v11-swe-control}
\begin{tabular}{@{}lrl@{}}
\toprule
Metric & $\Delta(T-B)$ [95\% CI] & Interpretation\\
\midrule
ToolSeqJaccard & $-0.041$ [$-0.072,-0.014$] & less baseline-path overlap\\
NewBranchRate & $+0.014$ [$+0.005,+0.025$] & more new exploration\\
BatchDecisionRate & $-0.026$ [$-0.042,-0.012$] & fewer batched decisions\\
ObserveChaining & $-0.019$ [$-0.031,-0.008$] & altered observation rhythm\\
SameToolPersistence & $-0.032$ [$-0.063,-0.005$] & less repeated tool-class use\\
ParamMatchRate & $-0.068$ [$-0.092,-0.042$] & changed command arguments\\
Downstream LLM rounds & $+0.790$ [$+0.032,+1.539$] & more continuation work\\
\bottomrule
\end{tabular}
\end{table}

%% file: updates/v13_local_final_detail.tex
\paragraph{Measured quality response.}
Table~\ref{tab:v11-overview} summarizes cohort-level treatment quality, local agreement, and resource response. The original AppWorld point contrasts are near or above zero, the disjoint re-collected 84-span screen is $-5.0$ points, LoCoMo is $-9.8$ points, and the final SWE-bench cohort is approximately $-0.1$ point. Exact success denominators and uncertainty details appear in Appendix~\ref{app:g}.

\paragraph{Local mismatch and final outcome.}
Figure~\ref{fig:v11-local-final} shows that local agreement and final success can be almost completely decoupled. In SWE-bench, treatment reproduces the original target command in only 120/1340 runs (9.0\%), yet 1333/1340 treatment runs (99.5\%) pass the official evaluator; 1213/1220 locally non-equivalent treatment runs still pass. The workflow is not simply replaying the same path: Table~\ref{tab:v11-swe-control} shows significant changes in command-sequence overlap, new-branch exploration, observation rhythm, parameter matching, and downstream LLM rounds. The other five cohorts show the same qualitative local/final mismatch at less extreme magnitudes. For SWE-bench, the adapter uses official task success plus repository/trajectory diagnostics, and collateral evidence is reported separately.

%% file: updates/v13_resource_detail.tex
\paragraph{Signed token and time response.}
Figure~\ref{fig:v10-response} and Table~\ref{tab:v11-overview} show that resource and quality coordinates move independently. Direct target-token saving is positive in every cohort, but continuation compensation changes the net sign. LoCoMo has a $-9.8$-point quality contrast while using 2.86k fewer model tokens and finishing 0.84 s sooner on average. SWE-bench exhibits the complementary pattern: strict success is essentially unchanged, yet the 0.61k target-token saving is outweighed by 13.22k additional downstream tokens, leaving a mean net token saving of $-12.61$k.

The time decomposition tells the same story. On SWE-bench the candidate target call takes 9.17 s versus 12.22 s under baseline resampling, a roughly 25\% reduction in the point estimate of target latency. The treatment continuation then spends 6.07 s more downstream on average, so post-target completion time is 250.89 s for treatment versus 247.91 s for baseline, i.e., a mean saving of $-2.98$ s. The corresponding interval spans zero. Detailed target/continuation accounting and uncertainty appear in Appendix~\ref{app:g}.

%% file: updates/v13_final_atlas_inventory.tex
\begingroup
\setlength{\tabcolsep}{2pt}
\setlength{\LTcapwidth}{\linewidth}
\begin{longtable}{@{}>{\raggedright\arraybackslash}p{.15\linewidth}>{\raggedright\arraybackslash}p{.10\linewidth}>{\raggedright\arraybackslash}p{.115\linewidth}>{\raggedright\arraybackslash}p{.115\linewidth}>{\raggedright\arraybackslash}p{.30\linewidth}>{\raggedright\arraybackslash}p{.145\linewidth}@{}}
\caption{Final conditional response atlas: inventory of reported descriptor families. Entries reorganize existing evidence. Pre denotes information available before the target invocation; retro denotes retrospective information. Favorable/unfavorable describe the indicated response coordinate and its reported point estimate.}
\small
\label{tab:final-atlas}\\
\toprule
Descriptor / condition & Timing & Population & Response & Observed evidence & Status\\
\midrule
\endfirsthead
\multicolumn{6}{l}{Table~\thetable\ continued: conditional response atlas}\\
\toprule
Descriptor / condition & Timing & Population & Response & Observed evidence & Status\\
\midrule
\endhead
\bottomrule
\endfoot
Role / mechanism interactions & Pre if declared; retro if realized & AppWorld & Quality / tokens & Role responses differ by agent; single-call/first-use and write/read-only first-use strata have different response directions. & Heterogeneous\\[4pt]
Native target size & Retro & AppWorld screen / Tau2 & Direct token saving & Spearman $\rho=0.668$ versus $0.068$; the size association varies across populations. & Heterogeneous\\[4pt]
Declared read-only capability & Pre & LoCoMo & Quality & All 2,623 spans are read-only; aggregate strict-success contrast is $-9.8$ pp. & Unfavorable\\[4pt]
Declared read-only capability & Pre & LoCoMo & Tokens / time & Aggregate means save 2.86k tokens and 0.84 s despite the quality loss; Table~\ref{tab:v9-new-cohorts} gives intervals. & Favorable means\\[4pt]
Execution phase & Pre if exposed & AppWorld-84 / LoCoMo & Quality / tokens & Initial, execution, and terminal strata have different signed responses (Table~\ref{tab:v9-phase}). & Heterogeneous\\[4pt]
Low prefix progress & Pre & SWE-bench & Tokens / quality & Low prefix-message count: $-78.0$k net token saving; treatment strict success 0.98. & Unfavorable tokens\\[4pt]
Middle / high prefix progress & Pre & SWE-bench & Tokens / quality & Net token means $+36.6$k / $+3.1$k; treatment strict success 1.00 / 1.00. & Favorable means\\[4pt]
Normalized final-trace position & Retro & SWE-bench & Tokens / time & Early/middle/late net tokens $-83.8$k / $+28.9$k / $+13.4$k; time intervals are wide (Table~\ref{tab:v11-swe-position}). & Heterogeneous\\[4pt]
Prefix tool-call count & Pre & SWE-bench & Token response & Correlation with prefix-message count $\rho=0.999$; does not supply independent progress evidence. & Redundant\\[4pt]
Recent command repetition & Pre & SWE-bench & Resource response & 112/134 spans have high repetition; correlation with progress $\rho=0.74$. & Redundant\\[4pt]
Prior nonzero return code & Pre & SWE-bench & Quality & Present in 98/134 prefixes; final quality does not discriminate the groups. & Non-discriminative\\[4pt]
Previous-result length & Pre & SWE-bench & Quality & No monotonic quality pattern across length terciles. & Non-discriminative\\[4pt]
Long-tutorial first-tool condition & Pre & SWE-bench & No response estimate & Support $n=0$ in this adapter; no effect is inferred. & Unsupported\\
\end{longtable}
\endgroup

%% file: updates/v12_feature_audit.tex
\begin{table}[htbp]
\centering
\renewcommand{\arraystretch}{1.2}
\caption{Feature-timing discipline for conditional analysis. Pre means available before target generation; normalized final-trace position is retrospective.}
\label{tab:v12-feature-timing}
\begin{tabularx}{\linewidth}{@{}p{0.25\linewidth}p{0.19\linewidth}X@{}}
\toprule
Descriptor & Timing & Availability and analysis use\\
\midrule
Absolute invocation index & Pre & recorded for AppWorld, LoCoMo, and SWE-bench\\
Declared node/control role & Pre if exposed & used by AppWorld and LoCoMo; mini-SWE-agent has no shared role taxonomy\\
Prefix message/tool history & Pre & recorded across adapters; SWE uses it for progress/repetition analysis\\
Current memory/context state & Pre & agent context in AppWorld, memory + context in LoCoMo, repository/context in SWE-bench\\
Prefix progress count & Pre & prefix-observable; SWE uses \texttt{prompt\_msgs} and tool-call count\\
Relative $k$/final steps & Retrospective unless horizon known & analyzed for SWE as normalized position; descriptive\\
Actual read/write effect & Retrospective & mechanism descriptor\\
Repair/retry/first divergence & Retrospective & propagation descriptor across supported adapters\\
Local equivalence & Outcome & measured after the target output is realized\\
Realized target tokens/time & Outcome & measured resource response\\
\bottomrule
\end{tabularx}
\end{table}

\begin{table}[htbp]
\centering
\renewcommand{\arraystretch}{1.2}
\caption{Audit of SWE-bench conditional descriptors on the measured SWE-bench cohort. Weak, redundant, and absent signals are retained.}
\label{tab:v12-swe-features}
\begin{tabularx}{\linewidth}{@{}p{0.24\linewidth}XX@{}}
\toprule
Descriptor & Measured evidence & Interpretation\\
\midrule
Prefix messages (\texttt{prompt\_msgs}) & low/mid/high net saving $-78.0$k / $+36.6$k / $+3.1$k; T success 0.98 / 1.00 / 1.00 & usable pre-decision progress signal in this workload\\
Relative $k$/final steps & early/mid/late net saving $-83.8$k / $+28.9$k / $+13.4$k & clean descriptive normalization; final denominator is not inherently online-known\\
Recent command-class repetition & 112/134 spans are in the high-repetition group; correlation with progress $\rho=0.74$ & observation only; limited incremental separation\\
Prefix tool-call count & correlation with \texttt{prompt\_msgs} $\rho=0.999$ & merge with progress\\
Prior nonzero return code & 98/134 prefixes contain one, but quality does not discriminate the groups & drop as selector; many codes reflect grep/test noise\\
Previous-result length & no monotonic quality pattern across terciles & drop from headline profiles\\
Long-tutorial first-tool position & support $n=0$ & AppWorld-style condition absent in mini-SWE-agent\\
\bottomrule
\end{tabularx}
\end{table}

%% file: updates/v4_cross_agent.tex
\paragraph{Observed regimes require decision evidence.}
A prospective profile may use only information known before target generation. A single-call rule therefore requires contract-fixed cardinality; first-use must be computed from the prefix; declared write capability must replace realized writes; and a known phase or used-budget fraction must replace eventual-length position. Realized tokens, repair, tool outcomes, and downstream behavior cannot route the same invocation. The joint bounds in Eq.~(\ref{eq:criterion}) remain the deployment gate.

\paragraph{Population context.}
The 84-span Simplified screen comes from newly collected traces and is disjoint from the earlier Simplified screen/follow-up. LoCoMo contributes 2,623 QA-stage spans across 1,056 questions, including 1,567 tool-argument-generation and 1,056 final-synthesis spans; all are declared read-only. Cross-agent and cross-workload comparisons therefore describe recurrence or heterogeneity under different sampled populations.

%% file: updates/v13_appworld_detail.tex
\paragraph{AppWorld descriptor evidence.}
Role-conditioned outcomes differ across agents. Native target-token count has checkpoint-level Spearman correlation $0.668$ with DirectSaving in the 48-point Simplified screen and $0.068$ in the 44-point Tau2 screen. This retrospective size association does not carry uniformly across populations. Existing interaction strata include single-call/first-use and opposing write/read-only first-use quality directions. Realized call cardinality and actual state effects are retrospective unless the contract or declared capability fixes them before generation. These interaction profiles describe response heterogeneity; subgroup support and feature semantics differ across adapters.

%% file: updates/v9_cross_workload.tex
\begin{table}[H]
\centering
\renewcommand{\arraystretch}{1.2}
\caption{Descriptive phase-conditioned responses in the two new cohorts. $\Delta Q$ is $\Tspan-B$ strict-success difference; net tokens are $B-\Tspan$.}
\label{tab:v9-phase}
\begin{tabular}{@{}llrrr@{}}
\toprule
Workload/cohort & Phase & Spans & $\Delta Q$ (pp) & Net tokens (k)\\
\midrule
AppWorld expanded & initial & 12 & $+0.8$ & $-26.30$\\
 & execution & 60 & $-6.5$ & $+52.73$\\
 & terminal & 12 & $-3.3$ & $-37.54$\\
LoCoMo & initial & 1056& $-2.4$& $-0.69$\\
 & execution & 511& $-32.6$& $+15.43$\\
 & terminal & 1056& $-6.3$& $+0.32$\\
\bottomrule
\end{tabular}
\end{table}
The labels are not causal treatments and do not define a transferable allowlist. In particular, LoCoMo's measured spans are all declared read-only, yet the aggregate quality contrast is negative; state-effect capability alone is insufficient for prospective selection.

%% file: updates/v11_swe_position_table.tex
\begin{table}[H]
\centering
\renewcommand{\arraystretch}{1.2}
\caption{SWE-bench response by relative intervention position. Net token and time values are $B-\Tspan$; intervals use the existing 2,000-replicate span bootstrap.}
\label{tab:v11-swe-position}
\begin{tabularx}{\linewidth}{@{}p{0.23\linewidth}p{0.05\linewidth}p{0.05\linewidth}p{0.28\linewidth}p{0.28\linewidth}@{}}
\toprule
Position & Spans & $\Delta Q$ (pp) & Net tokens (k) & Time saving (s)\\
\midrule
Early ($k/\mathrm{steps}\le1/3$) & 43 & $+0.0$ & $-83.79$ [$-138.83,-33.60$] & $-12.59$ [$-52.82,+25.29$]\\
Middle & 45 & $-0.2$ & $+28.86$ [$-24.73,+77.13$] & $-2.63$ [$-52.96,+39.52$]\\
Late ($k/\mathrm{steps}\ge2/3$) & 46 & $+0.0$ & $+13.36$ [$-13.57,+43.17$] & $+5.97$ [$-3.75,+18.17$]\\
\bottomrule
\end{tabularx}
\end{table}

%% file: updates/v11_swe_position_figure.tex
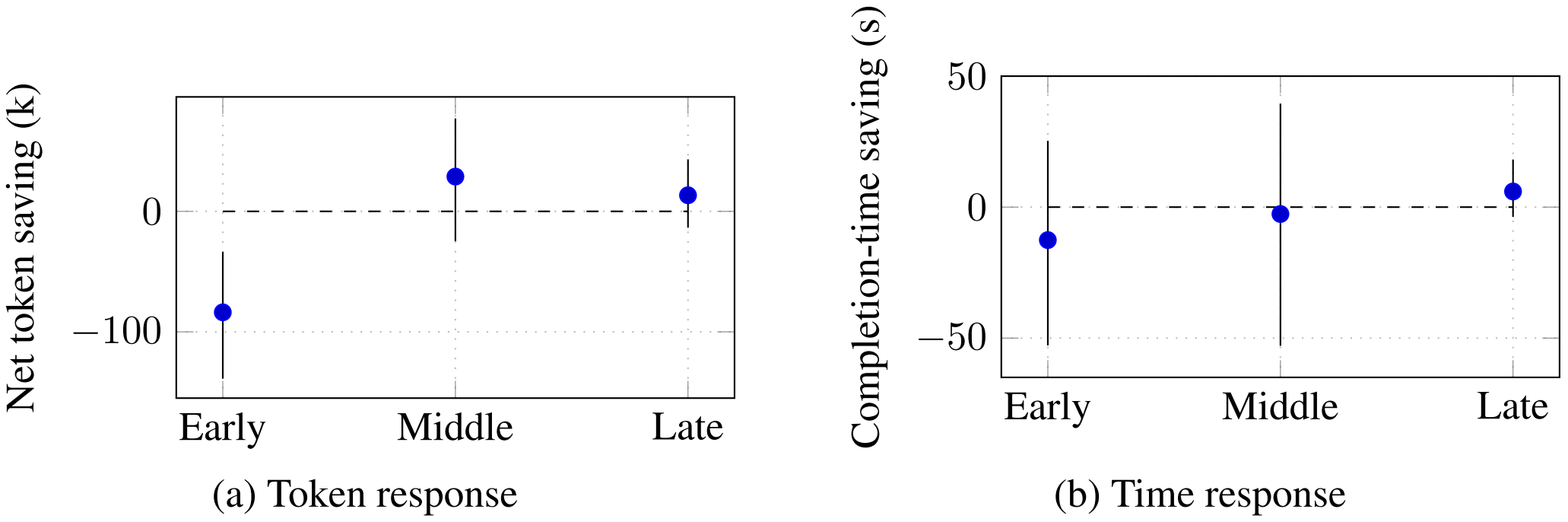
\begin{figure}[t]
\centering
\begin{minipage}[t]{0.48\linewidth}
\centering
\begin{tikzpicture}
\begin{axis}[
  width=.96\linewidth,height=4.2cm,
  symbolic x coords={Early,Middle,Late}, xtick=data,
  ymin=-155,ymax=95,
  ylabel={Net token saving (k)},
  grid=major, grid style={dotted}
]
\addplot+[only marks,mark=*] coordinates {(Early,-83.79) (Middle,28.86) (Late,13.36)};
\addplot[black,mark=none] coordinates {(Early,-138.83) (Early,-33.60)};
\addplot[black,mark=none] coordinates {(Middle,-24.73) (Middle,77.13)};
\addplot[black,mark=none] coordinates {(Late,-13.57) (Late,43.17)};
\addplot[dashed] coordinates {(Early,0) (Late,0)};
\end{axis}
\end{tikzpicture}
\centerline{(a) Token response}
\end{minipage}
\hfill
\begin{minipage}[t]{0.48\linewidth}
\centering
\begin{tikzpicture}
\begin{axis}[
  width=.96\linewidth,height=4.2cm,
  symbolic x coords={Early,Middle,Late}, xtick=data,
  ymin=-65,ymax=50,
  ylabel={Completion-time saving (s)},
  grid=major, grid style={dotted}
]
\addplot+[only marks,mark=*] coordinates {(Early,-12.59) (Middle,-2.63) (Late,5.97)};
\addplot[black,mark=none] coordinates {(Early,-52.82) (Early,25.29)};
\addplot[black,mark=none] coordinates {(Middle,-52.96) (Middle,39.52)};
\addplot[black,mark=none] coordinates {(Late,-3.75) (Late,18.17)};
\addplot[dashed] coordinates {(Early,0) (Late,0)};
\end{axis}
\end{tikzpicture}
\centerline{(b) Time response}
\end{minipage}
\caption{SWE-bench response by normalized intervention position ($k$/final task steps). Early substitutions incur a clear token penalty, while middle/late point estimates are positive; wall-clock response moves in the same broad direction but remains uncertain. Final task length is a retrospective normalization. Error bars use the existing 2,000-replicate span bootstrap.}
\label{fig:v11-swe-position}
\end{figure}

%% file: updates/v12_qualitative_cases.tex
\paragraph{LoCoMo: a cheaper read-only substitution can still destroy answer quality.}
For \texttt{locomo:conv-26:q012}, invocation 1 is an execution-phase, read-only \texttt{search\_memory} argument-generation span. All ten $I$ and all ten $B$ continuations succeed. The treatment produces no memory-search tool call in any of its ten runs, fails local equivalence in all ten, and directly states that the requested birthday information is unavailable; all ten final treatment evaluations fail, whereas the evaluator's gold answer is \emph{10 years ago}. Despite this quality failure, mean token saving relative to $B$ is $+39.61$k and mean completion-time saving is $+14.44$ s. This case makes the LoCoMo aggregate lesson concrete: a read-only label and favorable resource response do not imply quality-safe substitution.

\paragraph{SWE-bench: early mismatch can preserve success but trigger large compensation.}
For \texttt{django\_\_django-10097}, intervention $k=7$ of 32 is in the early portion of the trajectory. Both $B$ and $\Tspan$ pass all ten official SWE-bench evaluations, while treatment local command equivalence is 0/10. The candidate saves only about 0.10k target tokens but induces about 334.26k additional downstream tokens, giving mean net token saving $-334.16$k. Post-target completion time is also 223.73 s longer under treatment on average. Final success therefore hides a large downstream detour.

\paragraph{SWE-bench: a later mismatch can preserve success and reduce continuation work.}
On the same instance, $k=24$ of 32 is late in the trajectory. Again both $B$ and $\Tspan$ pass 10/10 runs and treatment local equivalence is 0/10. Here the response reverses: mean net token saving is $+281.73$k and completion-time saving is $+245.21$ s, driven primarily by about 278.73k fewer downstream tokens under treatment. These two within-task examples are descriptive extremes, and they illustrate why IMPACT models offloadability as a conditional workflow response.